%% file: main.tex
\documentclass[letterpaper, 10 pt, conference]{ieeeconf}
\IEEEoverridecommandlockouts
\usepackage{amsmath,amsfonts}
\usepackage{algorithmic}
\usepackage{algorithm}
\usepackage{array}
\usepackage[caption=false,font=normalsize,labelfont=sf,textfont=sf]{subfig}
\usepackage{textcomp}
\usepackage{stfloats}
\usepackage{url}
\usepackage{verbatim}
\usepackage{graphicx}
\usepackage{cite}
\usepackage{booktabs}
\usepackage{xcolor}
\usepackage{multirow} 
\newcommand{\wj}[1]{\textcolor{purple}{\textbf{[wj: #1]}}}
\newcommand{\shan}[1]{\textcolor{blue}{\textbf{[shan: #1]}}}

\begin{document}

\title{Validity Matters: Few-Shot Adaptive Curation of Simulation Trajectories for Sim-to-Real Robot Imitation Learning}

\author{
Shanshan Wang$^{1}$,
Anlan Yu$^{2}$,
Zaishu Chen$^{3}$,
Wenjun Lyu$^{4}$,
Haotian Wang$^{3}$,\\
Sijing Duan$^{5}$,
Yi Ding$^{6}$,
Yunhuai Liu$^{2}$,
and Desheng Zhang$^{1}$%
\thanks{$^{1}$Shanshan Wang and Desheng Zhang are with
Rutgers University, Piscataway, NJ, USA.
{\tt\small shanshan.wang@rutgers.edu,
desheng@cs.rutgers.edu}}%
\thanks{$^{2}$Anlan Yu and Yunhuai Liu are with
Peking University, Beijing, China.
{\tt\small yal6040@pku.edu.cn,
yunhuai.liu@pku.edu.cn}}%
\thanks{$^{3}$Zaishu Chen and Haotian Wang are with
JD Logistics, China.
{\tt\small chenzaishu.1@jd.com,
wanghaotian18@jd.com}}%
\thanks{$^{4}$Wenjun Lyu is with
The Hong Kong University of Science and Technology,
Hong Kong, China.
{\tt\small wenjunlyu@ust.hk}}%
\thanks{$^{5}$Sijing Duan is with
South China University of Technology,
Guangzhou, China.
{\tt\small duansj@scut.edu.cn}}%
\thanks{$^{6}$Yi Ding is with
The University of Texas at Dallas,
Richardson, TX, USA.
{\tt\small yi.ding@utdallas.edu}}%
}

        % <-this % stops a space
%\thanks{This paper was produced by the IEEE Publication Technology Group. They are in Piscataway, NJ.}% <-this % stops a space
%\thanks{Manuscript received April 19, 2026; revised June 12, 2026.}

% \markboth{IEEE ROBOTICS AND AUTOMATION LETTERS,~Vol.~11, No.~6, June~2026}%

% \IEEEpubid{0000--0000~\copyright~2026 IEEE}

\maketitle

\begin{abstract}
Simulation offers a scalable source of demonstrations for robot imitation learning. However, demonstrations that successfully complete tasks in the source simulator may lead to task failures when replayed in the target environment due to discrepancies in dynamics and control conditions, potentially compromising downstream policy sim-to-real performance. Assessing this demonstration reliability through physical robot replays requires costly execution and limits the available target environment feedback for data curation. We introduce CAST, a few-shot adaptive curation framework based on replay validity, defined as the probability that a demonstration’s recorded actions complete the task when replayed in the target domain. 
CAST meta-trains a trajectory evaluator across auxiliary execution environments and adapts its prediction head using a few target replay labels to estimate validity for all demonstrations in the simulation pool. 
To jointly consider execution validity and behavioral coverage, CAST selects a fixed-size subset through constrained optimal transport, matching its behavioral distribution to a validity-weighted reference while enforcing a minimum mean predicted validity score. 
Experiments on four manipulation tasks demonstrate improved policy success in both sim-to-sim and sim-to-real transfer.
\end{abstract}

% \begin{IEEEkeywords}
% Robot imitation learning, sim-to-real, few-shot data curation.
% \end{IEEEkeywords}

\input{01Introduction}

\input{05RelatedWork}
\input{02Motivation}

\input{03Method}
\input{04Experiment}
\input{07Conclusion}

\bibliographystyle{IEEEtran}

\bibliography{aaai2027}

% \end{thebibliography}

\end{document}

%% file: 01Introduction.tex
\section{Introduction}

Imitation learning enables robots to acquire manipulation skills from demonstrations, but collecting diverse demonstrations on physical robots is costly and difficult to scale \cite{agia2025cupid,belkhale2023data}. 
Automated data generation in simulation offers a scalable alternative \cite{zhou2026gentle}. However, simulation success alone does not ensure that the demonstrated actions remain effective on a physical robot, as differences in dynamics and controller responses can alter execution outcomes. 
This motivates sim-to-real data curation, which selects simulated demonstrations to improve the real-world performance of the policy trained on them.

Existing robot data curation methods assess demonstrations using different sources of evidence. Some exploit properties of the source dataset, such as state–action informativeness and behavioral redundancy~\cite{HejnaJ2025deminf,zhang2025scizor}. 
However, these criteria do not directly capture how changes in target dynamics and control affect the reliability of demonstrated actions. Others use target demonstrations or policy rollout feedback to estimate data relevance or contributions to policy learning~\cite{xie2025data,ChenA2025demo,agia2025cupid,lee2026quality,dass2026datamil}. 
These approaches incorporate deployment evidence, but relevance and estimated policy-level utility do not directly measure whether the actions recorded in a source demonstration remain reliable under target execution conditions.

Our key insight is to guide demonstration selection using replay validity, defined as the probability of task success when a demonstration’s recorded actions are replayed in the target domain under a specified protocol. In our motivating study, higher average replay validity is associated with higher target policy success across equally sized training datasets (Section \ref{sec:motivation}), supporting its use as a curation criterion.

% Our key insight is to guide demonstration selection using replay validity, defined as the probability of task success when a demonstration’s recorded actions are replayed in the target domain. 
% A predictor learned from auxiliary replay outcomes can be adapted using a few target replay labels to estimate validity for untested demonstrations. 
% In our motivating study, higher average replay validity is associated with higher target policy success across equally sized training datasets (Section \ref{sec:motivation}), supporting its use as a curation criterion.

\iffalse
Our key insight is to guide simulation data curation by the reliability of recorded source actions under target dynamics and control conditions. We formalize this reliability as replay validity, \(V\), defined as the probability that a source trajectory completes its task when its recorded actions are replayed in the target domain under a specified protocol. Our comparisons of datasets of equal size show that lower average \(V\) is associated with lower target policy success (Section \ref{sec:motivation}), motivating the use of this execution reliability signal to guide demonstration selection. 
\fi

However, using replay validity for data curation presents two challenges. 
First, collecting target replay outcomes requires robot execution and resets, limiting the available feedback. 
Since changes in dynamics and control affect trajectories differently, an evaluator must adapt to target conditions from few labeled replays and generalize to untested demonstrations. 
Second, high individual validity does not guarantee a useful training set. Selecting only the highest-scoring demonstrations may overrepresent similar behaviors, whereas preserving source coverage without considering validity may retain unreliable actions. 
Effective selection must therefore jointly consider predicted replay \emph{validity} and \emph{behavioral coverage} of diverse observation and action patterns in the source dataset.

To solve these challenges, we introduce \textbf{CAST} (\textbf{C}ross-domain \textbf{A}daptive \textbf{S}election of \textbf{T}rajectories), which estimates the replay validity of simulation demonstrations and uses these estimates to guide subset selection. 
Specifically, CAST first meta-trains a trajectory evaluator across auxiliary environments and adapts its prediction head using a few target replay outcomes, enabling validity prediction throughout the simulation pool. 
For data selection, CAST constructs a reference distribution over source behaviors, weighting each demonstration’s contribution according to its predicted validity. 
It then selects a fixed-size subset by minimizing the optimal transport distance \cite{ot2013} between the subset’s behavioral distribution and this reference, subject to a minimum mean predicted validity.
% We introduce CAST to address these challenges. CAST trains its evaluator across auxiliary domains with the objective of adapting to a new domain from a small set of replay labels. This meta-learning procedure supports adaptation using target feedback, after which the evaluator predicts \(V\) throughout the source pool. For data selection, CAST uses these predictions to assign relative importance to different source behaviors, forming a reference distribution that specifies what the selected set should represent. An optimal transport objective compares the behavioral distribution of a selected subset with this reference and guides the choice of complementary demonstrations. Predicted validity thus determines where coverage is emphasized, while the selection objective ensures that the demonstrations collectively represent the resulting reference.
Our contributions are threefold:
\begin{itemize}

\item To our knowledge, we are the first to formalize replay validity as a target-dependent criterion for curating simulation demonstrations and provide empirical evidence linking it to downstream policy performance.

%use predicted target replay validity to guide simulation data curation with limited target execution feedback. We exploit differences in target replay success among action sequences that complete the task in the source domain, using these differences to inform demonstration selection.

\item We design CAST, a few-shot adaptive curation framework for sim-to-real robot imitation learning.
First, we meta-learn a replay validity evaluator across auxiliary domains and adapt it to the target domain using few replay labels. Second, we formulate subset selection as a constrained optimal transport problem that encourages coverage of reliable source behaviors through a validity-weighted reference distribution, while enforcing a minimum mean predicted validity for the selected subset.
%We introduce CAST with two technical innovations: a meta-learned evaluator that transfers replay validity estimation from auxiliary domains using a few target replay labels, and a validity-guided optimal transport objective that combines a validity-weighted behavioral reference with a minimum mean predicted validity constraint to jointly account for execution reliability and behavioral coverage.

\item We evaluate CAST on four manipulation tasks in both sim-to-sim and sim-to-real transfer, demonstrating improved policy success over the evaluated curation baselines. 
Ablations further show the benefits of combining validity prediction with behavioral coverage.%Ablations further show that combining predicted replay validity with behavioral coverage outperforms selection based on either signal alone.

\end{itemize}

%% file: 05RelatedWork.tex
\section{Related Work}

\subsection{Robot Data Curation}
\label{sec:robot_data_curation}

Existing robot data curation methods can be broadly grouped
according to the evidence used to guide selection or reweighting.
\emph{Source-data-driven methods} derive curation signals from
the statistical structure, behavioral patterns, or learning
losses of the candidate data.
DemInf~\cite{HejnaJ2025deminf} ranks demonstrations using estimates
of state--action mutual information, while
SCIZOR~\cite{zhang2025scizor} filters suboptimal and redundant
transitions through task progress estimation and joint
visual--action similarity.
Re-Mix~\cite{hejna2025remix} learns domain-level mixture weights
through distributionally robust optimization.
\emph{Target-reference-driven methods} use explicit references
for the desired task or behavior, including demonstrations
and policy rollout feedback.
IWR~\cite{xie2025data} retrieves prior data using estimated
density ratios between target-demonstration and prior-data
distributions.
Quality over Quantity~\cite{lee2026quality} and
DataMIL~\cite{dass2026datamil} use validation demonstrations
to estimate candidate data contributions to reducing
imitation loss on those references.
Demo-SCORE~\cite{ChenA2025demo} learns a quality classifier
from successful and failed policy rollouts to score
demonstrations, whereas CUPID~\cite{agia2025cupid} estimates
their influence on closed-loop policy return.
CAST uses execution feedback to estimate \emph{replay validity}:
whether the actions recorded in a source demonstration remain
effective under target dynamics and control conditions.
We learn an evaluator from source-action replay outcomes
across auxiliary execution domains and adapt it using a few
target replay labels.
Its predictions guide optimal transport selection that
combines predicted replay validity with behavioral coverage.

\subsection{Synthetic Robot Data Generation and Validation}
\label{sec:synthetic_data}

Simulation pipelines such as MimicGen~\cite{mandlekar2023mimicgen}, DemoGen~\cite{xue2025demogen}, and RoboCasa~\cite{robocasa2024} expand source demonstrations across new objects, scenes, and tasks. These pipelines commonly rely on task success checks
or motion feasibility constraints. More recent video diffusion \cite{li2026manipdreamer3d} and world model \cite{yu2026wm} approaches synthesize robot observations or demonstrations with greater visual and behavioral diversity.
% These methods assess whether generated content is semantically consistent~\cite{patel2026robotic}, geometrically plausible~\cite{li2026manipdreamer3d}, or executable under simulation-side constraints~\cite{kim2026robocurate}.
% These pipelines commonly validate generated data through simulation task completion~\cite{}, plan feasibility~\cite{}, instruction consistency~\cite{}, geometric grounding~\cite{}, or embodiment compatibility~\cite{}. 
Such checks primarily assess whether generated trajectories are consistent and executable in simulation. 
%CAST begins after this stage: every candidate trajectory has already succeeded in simulation, and the remaining question is whether that success remains reliable on the real robot.
CAST operates after this stage, assuming candidate trajectories have already succeeded in simulation and focusing on whether that success transfers to the real robot.

%% file: 02Motivation.tex
\section{Motivation and Problem Formulation}\label{sec:motivation}

\begin{figure}[t!]
  \centering
  \includegraphics[scale=0.21]{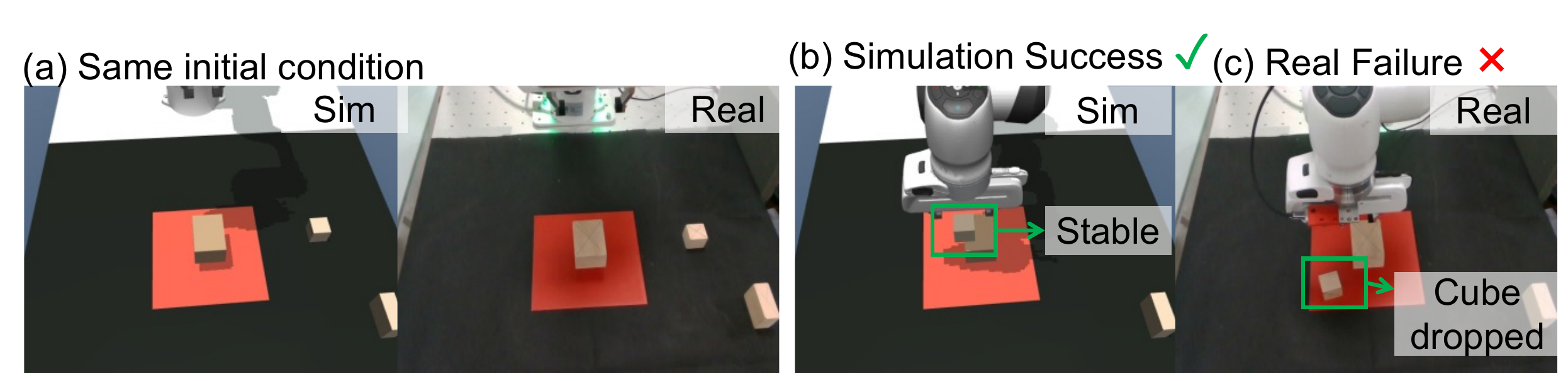}
  \caption{\textbf{Simulation success does not guarantee deployment validity.} 
  %The same recorded trajectory produces a stable stack in simulation, but the cube topples during real replay due to physical discrepancies between simulation and reality.
  }
  \label{fig:1trajRim2real}
\end{figure}

\begin{figure}[t!]
  \centering
  \includegraphics[width=\linewidth]{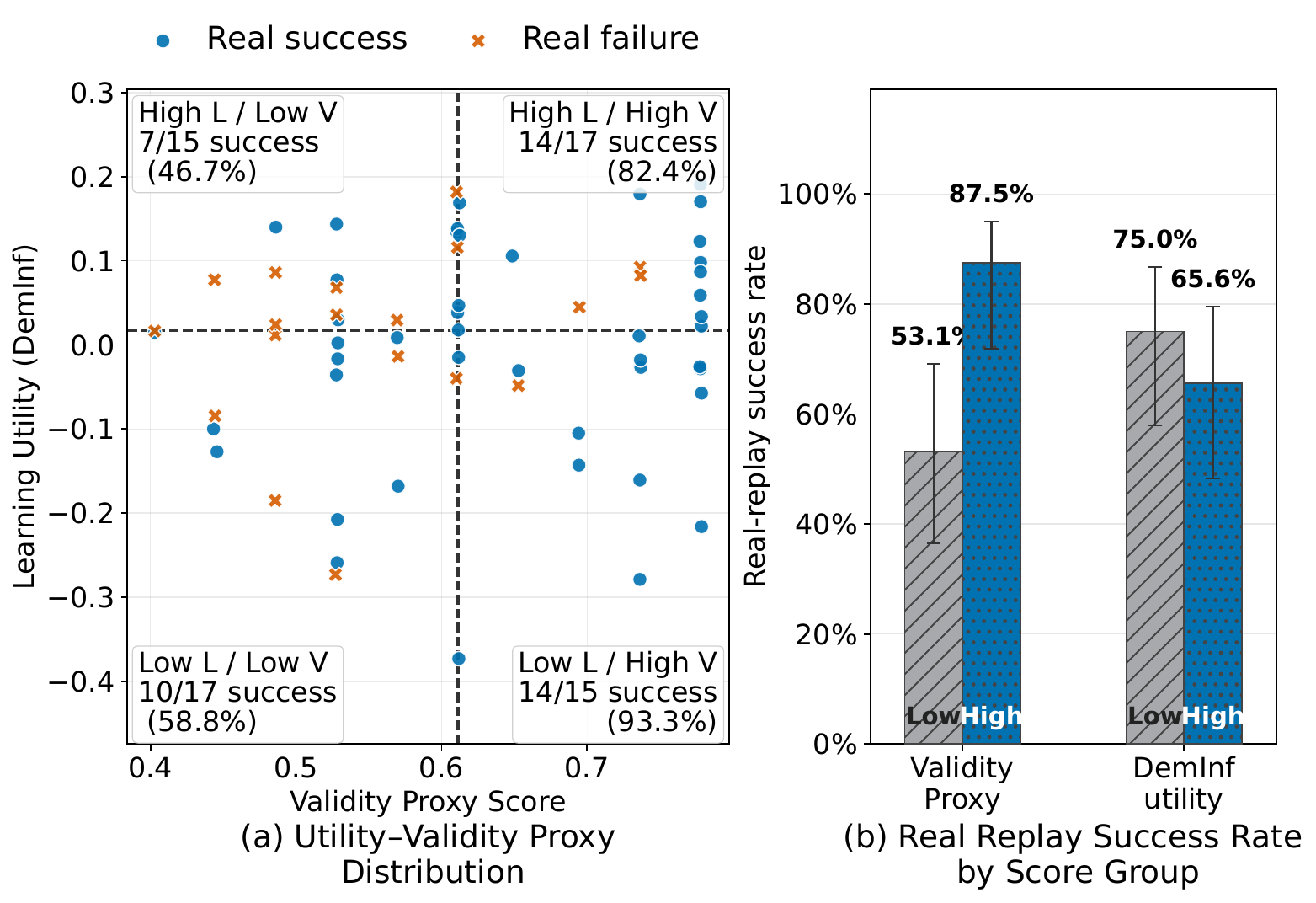}
  \caption{\textbf{High demonstration utility does not imply deployment validity.} (a) Simulation-successful trajectories plotted by DemInf utility and validity proxy, with each proxy predicted without using the corresponding replay label. Even among high-utility trajectories, replay success rates differ substantially between low and high validity proxies. (b) Real-world replay success rates after median splits of both scores. Higher validity proxies correspond to higher replay success rates, whereas higher DemInf scores do not. Error bars indicate 95\% Wilson confidence intervals.}
  % \vspace{-3mm}
  \label{fig:2motivation}
\end{figure}

\begin{table}[t!]
    \centering
    \caption{
        Impact of trajectory reliability on downstream policy performance.
        Policy success rates are averaged over three training seeds.
    }
    \label{tab:validity_policy}
    \footnotesize
    \setlength{\tabcolsep}{5pt}
    \begin{tabular}{lccc}
        \toprule
        Training Dataset
        & Mean $V_B$ $\uparrow$
        & Success (A) $\uparrow$
        & Success (B) $\uparrow$ \\
        \midrule
        $D_0$ + High-V
        & 89.55\% & 40.00\% & 34.67\% \\
        $D_0$ + Neutral
        & 73.77\% & 38.67\% & 34.00\% \\
        $D_0$ + Low-V
        & 56.31\% & 36.00\% & 31.33\% \\
        \bottomrule
    \end{tabular}
\end{table}

\subsection{Motivation}
\label{sec:motivation}

To illustrate the discrepancy between simulation and real-world execution, we establish a cube-stacking task with matched scene configurations in simulation and on a physical robot. We generate demonstrations in simulation and replay the recorded actions of successful task executions on the real robot.
Among 64 simulation-successful cube-stacking trajectories replayed on a real robot, 19 (29.7\%) failed despite matched initial configurations and recorded open-loop actions (Figure~\ref{fig:1trajRim2real}). Meanwhile, we find that source-data-driven quality criteria do not necessarily capture this discrepancy. As shown in Figure~\ref{fig:2motivation}, splitting these trajectories by their DemInf \cite{HejnaJ2025deminf} scores yields real-replay success rates of 75.0\% and 65.6\% for the lower- and higher-scored halves, which does not show a correlation between the score and task success. In contrast, the low- and high-validity groups identified by our real-calibrated validity score (in section \ref{sec:validity}) achieve success rates of 53.1\% and 87.5\%, respectively.  
This suggests that existing demonstration-quality measures may not adequately capture whether recorded actions remain effective under target dynamics and control conditions, motivating curation methods that explicitly assess target-domain replay validity.

More importantly, we show that the validity score could affect the performance of the learned policy. We construct three equally sized training datasets, each containing 67 shared trajectories (\(D_0\)) and 67 additional trajectories. For each trajectory generated in simulation environment A, we estimate its replay reliability \(V_B\) as the average success rate over 20 executions in simulation environment B. As shown in Table \ref{tab:validity_policy}, 
% the High-V, Neutral, and Low-V datasets have average \(V_B\) scores of 89.55\%, 73.77\%, and 56.31\%, respectively. Averaged over three training seeds, policies trained on these datasets achieve success rates of 40.00\%, 38.67\%, and 36.00\% in environment A, and 34.67\%, 34.00\%, and 31.33\% in environment B. 
under identical training-data budgets, lower average replay reliability consistently corresponds to lower downstream policy success. These findings motivate validity-aware data curation that considers not only the learning value of simulated trajectories but also their reliability beyond the source simulation.

\subsection{Problem Formulation}

We model each execution domain as a finite-horizon MDP
$\mathcal{M}_d=\langle\mathcal{S},\mathcal{A},P_d,r,\mu_{0,d},T\rangle$,
where $\mathcal{S}$ and $\mathcal{A}$ are the
state space and robot action space,
$P_d(s'\mid s,a)$ is the transition kernel,
$r$ is a binary terminal reward indicating task success,
$\mu_{0,d}$ is the initial state distribution,
and $T$ is the horizon.
The source domain is the simulation environment in which demonstrations are collected, while the target domain is the environment in which the learned policy is deployed. The target domain can be another simulation environment or a physical robot setup.
The source and target domains share the same task and action space but may differ in physical dynamics and robot control conditions. These differences are reflected in their transition models, $P_{\mathrm{src}}$ and $P_{\mathrm{tgt}}$, under which the same action sequence may lead to different task outcomes.

Given $N$ demonstrations collected from successful task
executions in the source domain,
$\mathcal{D}_{\mathrm{sim}}^{+}=\{\tau_i\}_{i=1}^{N}$,
our goal is to select a subset
$\mathcal{D}_{\mathrm{curated}}
\subseteq \mathcal{D}_{\mathrm{sim}}^{+},
\quad
|\mathcal{D}_{\mathrm{curated}}|=K,$
where $K$ is the selection budget.
Let $\pi_{\mathcal{B}}$ denote the policy trained by
behavior cloning on a dataset $\mathcal{B} \subseteq \mathcal{D}_{\mathrm{sim}}^{+}$, and
$J_{\mathrm{tgt}}(\pi_{\mathcal{B}})$ denote its task
success probability in the target domain.
We aim to improve $J_{\mathrm{tgt}}$ through demonstration
selection by considering both the reliability of recorded
actions under target conditions and the behavioral coverage
of the selected subset.

To guide selection, we assess the validity of recorded
source actions under target conditions.
Let $Y_i^{\mathrm{tgt}}\in\{0,1\}$ indicate whether replaying the recorded actions of \(\tau_i\) in the target domain successfully completes the task.
We define the replay validity of \(\tau_i\) as the probability of successful replay under a specified protocol:
$V_i^{\mathrm{tgt}}
=
\Pr\!\left(Y_i^{\mathrm{tgt}}=1\mid\tau_i\right)$.
CAST learns a validity evaluator from auxiliary-domain
replays and adapts it using target outcomes from a calibration
subset $\mathcal{C}\subseteq\mathcal{D}_{\mathrm{sim}}^{+}$,
with $|\mathcal{C}|\ll N$.
The predicted validities, together with source behavioral
coverage, guide the selection of $K$ original demonstrations
for downstream policy training.

%% file: 03Method.tex
\section{Method: CAST}
\label{sec:method}
\begin{figure*}[t]
  \centering
  \vspace*{5pt}
  \includegraphics[width=0.95\textwidth]{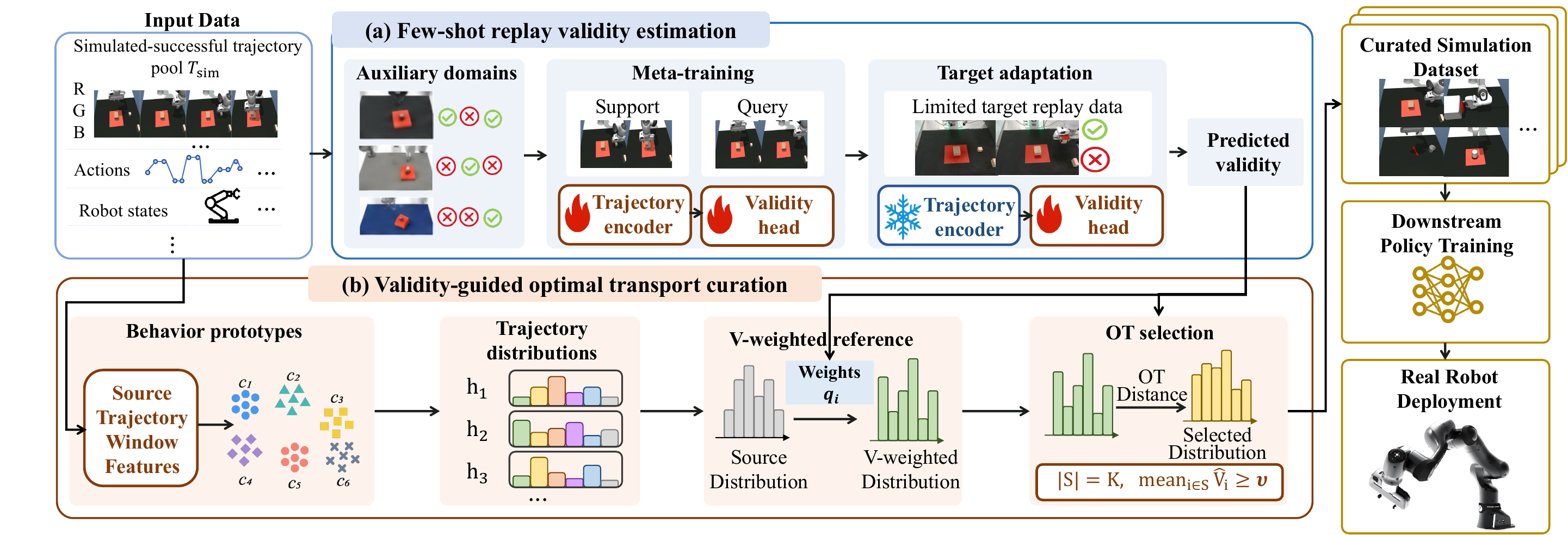}
  \caption{Overview of CAST. 
  %CAST meta-trains a replay validity evaluator across auxiliary domains and adapts its prediction head using limited target replay feedback. Its predictions guide optimal transport selection through a validity-weighted behavioral reference and a lower bound on the subset’s mean predicted validity. The selected simulation demonstrations are used to train the downstream policy.
  %Overview of the CAST framework. CAST learns a replay validity evaluator across auxiliary domains and adapts it using limited target replay feedback. The predicted validities guide optimal transport selection by weighting the behavioral reference distribution and constraining the mean validity of the selected subset. The curated demonstrations are then used to train a policy for deployment in the target domain.
  }
  % \vspace{-2mm}
  \label{fig:2cast}
\end{figure*}
\subsection{Overview}
\label{sec:method_overview}
As shown in Figure~\ref{fig:2cast}, CAST consists of two main modules: few-shot replay validity estimation and validity-guided optimal transport selection. The first module learns a trajectory evaluator across auxiliary environments and adapts it using limited target replay feedback to predict the validity of source demonstrations. The second module uses these predictions to select a representative subset that balances target execution reliability and behavioral coverage. The selected demonstrations are then used for policy training and deployment in the target environment.
% As shown in Figure \ref{fig:2cast}, we present CAST, a framework for curating simulation demonstrations by jointly considering their predicted replay validity in the target environment and behavioral coverage within the selected dataset. 
% Given a source demonstration pool and a limited budget of target replay labels, CAST combines validity prediction with optimal transport selection. We first meta-learn a trajectory evaluator from replay outcomes across auxiliary environments with different physical and control conditions. For a new target environment, we adapt the evaluator using a small number of target replay labels and predict replay validity \(V\) throughout the source pool. We then incorporate the predicted validity scores into the construction of a reference distribution over source behaviors, giving greater emphasis to behaviors predicted to remain reliable in the target environment. Optimal transport guides the selection of a subset that represents this reference, coupling execution reliability with coverage of the demonstrated behaviors. The selected simulation trajectories are subsequently used for downstream policy training and evaluation in the target environment.
% \al{Also seems too detailed? Maybe we can simplify with brief descriptions on the modules and how they work together in Fig.3.}

\subsection{Few-Shot Replay Validity Estimation}\label{sec:validity}

To estimate simulation data validity in a new target domain with less overhead, we introduce a meta-learning framework that supports fast adaptation to the new domain with only few-shot replay data. Specifically, we estimate replay validity using a shared trajectory encoder and a prediction head that adapts from a small set of target replay labels. Each label \(y_{i,d}\in\{0,1\}\) records the outcome of replaying the recorded actions of source trajectory \(\tau_i\) under the replay protocol of environment \(d\). Auxiliary replay data provide supervision for learning how demonstration validity varies across different domains.

\subsubsection{Trajectory Encoding} Each source trajectory is represented by a feature sequence $X_i=(x_{i1},\ldots,x_{iT_i})$, where $T_i$ is the number of time steps. At each time step, $x_{it}$ concatenates visual features extracted from the top and wrist RGB images using a DINOv2-S/14 \cite{oquab2024dinov} encoder with the 6-DoF relative end-effector Cartesian pose.
% Continuous features are normalized using statistics fitted on auxiliary training trajectories, and these statistics remain fixed during target adaptation and prediction. 
% An MLP encodes each time step, and a bidirectional GRU aggregates the resulting sequence. The final forward and backward hidden states are concatenated and projected into a trajectory embedding \(e_i=g_\theta(X_i)\). 
A multilayer perceptron (MLP) encodes each descriptor, and a bidirectional gated recurrent unit (GRU) network processes the sequence in chronological and reverse chronological order. After processing the complete sequence, the final state from each direction is concatenated and linearly projected into a trajectory embedding \(e_i=g_\theta(X_i)\). Here, \(g_\theta\) denotes the complete encoder. 
A logistic head with parameters \(\phi=(w,b)\) predicts the replay validity of trajectory $\tau_i$:
\[
\hat V_i(\theta,\phi)
=
\sigma\!\left(w^\top g_\theta(X_i)+b\right),
\qquad
\phi=(w,b),
\]
where \(\theta\) denotes the encoder parameters and \(\sigma\) is the sigmoid function. With the prediction head adapted to domain $d$,
$\hat{V}_i$ estimates the probability \(V_d(\tau_i)\) that the recorded
actions of $\tau_i$ successfully complete the task
when replayed in that domain.

% \subsubsection{Episodic Meta-training} 
\subsubsection{Episodic Meta-training}
To enable reliable validity prediction with limited target
feedback, we use meta-learning to transfer replay experience
from auxiliary domains to a new target domain.
Specifically, we adopt an ANIL-style~\cite{anil2020} scheme
to learn a shared trajectory encoder and a prediction head
initialization across auxiliary domains, and then adapt
the prediction head using a few target replay labels.

\textit{Episode construction.}
During meta-training, we simulate the process of adapting the evaluator to different execution domains. In each episode $m$, we sample labeled replay data from one auxiliary domain and divide them into a support set $\mathcal S_m$ for adapting the prediction head and a query set $\mathcal Q_m$ for evaluating its predictions after adaptation.
This process simulates adaptation to different execution
conditions with limited feedback.

\textit{Inner-loop adaptation.}
For a labeled set $\mathcal D$ containing trajectory features
$X_i$ and binary replay outcomes $y_i$, we define the
prediction loss as the mean binary cross-entropy:
\[
\begin{aligned}
\mathcal L_{\mathrm{BCE}}(\mathcal D;\theta,\phi)
=&-\frac{1}{|\mathcal D|}
\sum_{(X_i,y_i)\in\mathcal D}
\big[
y_i\log \hat V_i(\theta,\phi)\\
&+(1-y_i)\log(1-\hat V_i(\theta,\phi))
\big],
\end{aligned}
\]
where $|\mathcal D|$ is the number of labeled examples.
Within each episode $m$, we keep the encoder parameters
$\theta$ fixed and initialize the prediction head with
$\phi_m^{(0)}=\phi_0$, where $\phi_0$ denotes the shared
head initialization. The head is adapted on the support
set $\mathcal S_m$ through $J$ gradient updates:
\[
\phi_m^{(j+1)}
=
\phi_m^{(j)}
-
\alpha
\left.
\nabla_{\phi}
\left[
\mathcal L_{\mathrm{BCE}}(\mathcal S_m;\theta,\phi)
+
\frac{\lambda}{2}\|\phi-\phi_0\|_2^2
\right]
\right|_{\phi=\phi_m^{(j)}},
\]
where $j=0,\ldots,J-1$, $\phi_m^{(j)}$ denotes the head
parameters after $j$ updates, $\alpha$ is the adaptation
learning rate, and $\lambda$ controls regularization
toward the shared initialization.

\textit{Outer-loop optimization.}
After adaptation, the predictor is evaluated on the
corresponding query set $\mathcal Q_m$.
Each meta-batch consists of $M$ episodes, and the meta
objective is defined as the average query loss:
\[
\mathcal L_{\mathrm{meta}}(\theta,\phi_0)
=
\frac{1}{M}
\sum_{m=1}^{M}
\mathcal L_{\mathrm{BCE}}
\left(\mathcal Q_m;\theta,\phi_m^{(J)}\right).
\]
We minimize this objective by jointly updating the encoder
parameters $\theta$ and the shared head initialization
$\phi_0$, differentiating through all inner-loop updates.
This encourages the evaluator to learn trajectory
representations that support effective prediction after
adaptation with limited replay feedback.

\subsubsection{Target Adaptation and Prediction} For a new target environment, we initialize the evaluator from the meta-trained parameters \((\theta^\star,\phi_0^\star)\). The encoder and normalization statistics are fixed, while the head is adapted on the target support set \(\mathcal S_t\) using the same regularized update. After \(J\) updates, the adapted head is \(\phi_t^{(J)}=(w_t^{(J)},b_t^{(J)})\). We freeze this head and compute the target replay validity estimate for each candidate:
\[
\hat V_i
=
\sigma\!\left[
\left(w_t^{(J)}\right)^\top
g_{\theta^\star}(X_i)
+
b_t^{(J)}
\right].
\]
% Thus, \(\hat V_i\) is the prediction of \(V_t(\tau_i)\) produced by the target-adapted evaluator. These predictions provide the validity signal for the subsequent demonstration selection stage.
The resulting \(\hat V_i\) estimates the trajectory’s replay validity under the target conditions and provides the validity signal for subsequent data selection.

\subsection{Trajectory and Dataset Representation}

Selecting demonstrations solely by predicted replay validity may result in a subset containing redundant behaviors. To account for behavioral coverage, we construct a set of behavior prototypes from the entire source dataset. Each prototype is a cluster center representing similar local behavior patterns. We represent each trajectory by the distribution of its windows over these prototypes and each dataset by aggregating its trajectory distributions. This enables the comparison of behavioral distributions during subsequent subset selection.

\subsubsection{Window Representation} Consider a source dataset containing \(N\) trajectories. For trajectory \(\tau_i\), let \(\mathcal W_i\) denote the set of valid starting indices for action windows of length \(H\), and let \(m_i=|\mathcal W_i|>0\) be the number of such windows. At each index \(k\in\mathcal W_i\), we construct $u_{ik}
=
\operatorname{concat}\!\left(
f_{\mathrm{vis}}(I^{\mathrm{top}}_{ik}),
f_{\mathrm{vis}}(I^{\mathrm{wrist}}_{ik}),
s_{ik},
a_{ik},\ldots,a_{i,k+H-1}
\right)
\in\mathbb R^{d_u},
$
where \(I^{\mathrm{top}}_{ik}\) and \(I^{\mathrm{wrist}}_{ik}\) are the top and wrist camera images, \(s_{ik}\) denotes the robot state represented by its joint angles, and \(a_{ik}\) denotes the recorded
6-DoF relative end-effector action. The operator \(\operatorname{concat}\) concatenates these vectors in the indicated order, and \(d_u\) denotes the resulting descriptor dimension. We obtain each visual descriptor from the CLS token of a frozen DINOv2 \cite{oquab2024dinov} encoder \(f_{\mathrm{vis}}\). This representation associates the visual and robot context at the beginning of a window with the subsequent actions in their original temporal order.
We normalize the window descriptors to account for differences in feature scales and trajectory lengths. Let \(\tilde u_{ik}\) denote the window descriptor after standardization and block-wise rescaling. 
% We further map it into a compact nonlinear feature space using a fixed random Fourier feature (RFF) mapping \al{why do we use this fourier mapping here?}:
% \[
% \tilde u_{ik}
% =
% \psi(\tilde u_{ik})
% =
% \frac{1}{\sqrt{R}}
% \begin{bmatrix}
% \cos(\Omega\tilde u_{ik})\\
% \sin(\Omega\tilde u_{ik})
% \end{bmatrix}
% \in\mathbb R^{2R},
% \]
% where \(\Omega\in\mathbb R^{R\times d_u}\) is a fixed random frequency matrix, \(R\) is the number of frequency vectors. The resulting features \(\tilde u_{ik}\) are used for subsequent behavior prototype construction.\al{behavior prototype construction?} All normalization statistics and mapping parameters are computed from the source data and remain fixed throughout curation.

\subsubsection{Behavior Prototype Construction via K-Means} We construct a set of \(L\) prototypes, \(\mathcal C=\{c_\ell\}_{\ell=1}^{L}\), with \(c_\ell\in\mathbb R^{d_u}\), by optimizing the weighted quantization objective:
\[
\min_{\mathcal C}\;
\frac{1}{N}
\sum_{i=1}^{N}
\frac{1}{m_i}
\sum_{k\in\mathcal W_i}
\min_{\ell\in\{1,\ldots,L\}}
\left\|\tilde u_{ik}-c_\ell\right\|_2^2 .
\]
Here, \(N\) denotes the number of source trajectories, and \(m_i\) is the number of valid windows in trajectory \(\tau_i\). Each action window within trajectory \(\tau_i\) is weighted by $1/(Nm_i)$ to ensure that all trajectories contribute equally to prototype construction, regardless of their lengths. We optimize this objective using weighted K-means++
initialization followed by deterministic Lloyd updates. Once the prototypes are obtained, each action window is assigned to its nearest prototype:
\[
\kappa(i,k)
=
\underset{\ell\in\{1,\ldots,L\}}{\arg\min}
\left\|\tilde u_{ik}-c_\ell\right\|_2^2,
\]
where $\kappa(i,k)$ denotes the prototype index assigned to the k-th window of trajectory $\tau_i$.

\subsubsection{Trajectory and Dataset Subset Distributions}
Using the constructed prototypes, we represent each
trajectory by the distribution of its local behaviors:
\begin{equation}
n_{i\ell} =
\sum_{k\in\mathcal W_i}
\mathbf{1}[\kappa(i,k)=\ell],
\qquad
h_{i\ell}=\frac{n_{i\ell}}{m_i},
\end{equation}
where $\mathbf{1}[\cdot]$ is the indicator function,
$n_{i\ell}$ counts the windows assigned to prototype
$\boldsymbol c_\ell$, and $h_{i\ell}$ denotes their
proportion within trajectory $\tau_i$.
Each trajectory is thus represented by a normalized
histogram
$ h_i=(h_{i1},\ldots,h_{iL}),
\sum_{\ell=1}^{L}h_{i\ell}=1$.

For any nonempty subset
$\mathcal B\subseteq\mathcal D_{\mathrm{sim}}^{+}$,
its behavioral distribution is obtained by aggregating
the distributions of its constituent trajectories:
\begin{equation}
\boldsymbol p(\mathcal B)
=
\frac{1}{|\mathcal B|}
\sum_{\tau_i\in\mathcal B}\boldsymbol h_i,
\end{equation}
where $|\mathcal B|$ is the number of trajectories in
the subset. 

\subsection{Validity-Guided Optimal Transport Curation}

Given the predicted replay validities \(\{\hat{V}_i\}_{i=1}^{N}\) and trajectory distributions \(\{{h}_i\}_{i=1}^{N}\), CAST aims to select \(K\) demonstrations while accounting for both validity and behavioral coverage.
Since selection based solely on validity may underrepresent certain local behaviors, we construct a reference distribution that assigns greater weight to trajectories with higher predicted validity. We then use optimal transport \cite{ot2013} to match the selected subset's distribution to this reference while enforcing a minimum mean predicted validity.

\subsubsection{Validity-Weighted Reference Distribution}
We construct the reference by giving greater weight to
trajectories with higher predicted replay validity.
Specifically, we define
\begin{equation}
q_i =
\frac{1}{2}
+
\frac{\operatorname{midrank}(\hat V_i)-1}{N-1},
\label{eq:validity_weights}
\end{equation}
where $\operatorname{midrank}(\hat V_i)$ denotes the
ascending rank among the $N$ candidate trajectories,
with ties assigned their average rank.
The weights lie in $[0.5,1.5]$: higher-ranked trajectories
contribute more to the reference, while the positive
lower bound keeps all observed behavior patterns
represented.
The reference distribution
$\boldsymbol{\rho}_V=(\rho_{V,1},\ldots,\rho_{V,L})$
is defined by
\begin{equation}
\rho_{V,\ell}
=
\frac{\sum_{i=1}^{N}q_i h_{i\ell}}
     {\sum_{i=1}^{N}q_i},
\qquad \ell=1,\ldots,L,
\label{eq:validity_reference}
\end{equation}
where $q_i$ is the validity-based weight of trajectory $\tau_i$. The resulting reference distribution is $\boldsymbol{\rho}_V=(\rho_{V,1},\ldots,\rho_{V,L})$, with $\sum_{\ell=1}^{L}\rho_{V,\ell}=1$. Compared with the original source distribution, the weighted reference assigns greater probability mass to local behaviors more prevalent in trajectories with higher predicted validity, while preserving the representation of other behaviors. Since each trajectory contributes to multiple behavior prototypes through its windows, matching this reference encourages the selection of complementary trajectories that collectively provide broad coverage of local behaviors associated with high-validity demonstrations.

\subsubsection{Constrained Subset Selection}
For each of the $N$ candidate source trajectories, let
$\delta_i\in\{0,1\}$ indicate whether trajectory $\tau_i$
is selected, and let
$\boldsymbol{\delta}=(\delta_1,\ldots,\delta_N)$
denote the selection vector.
For a subset containing $K$ trajectories and satisfying
$\sum_{i=1}^{N}\delta_i=K$, the probability mass assigned
to behavior prototype $c_\ell$ is
\begin{equation}
    p_\ell(\boldsymbol{\delta})
    =
    \frac{1}{K}
    \sum_{i=1}^{N}\delta_i h_{i\ell},
    \qquad \ell=1,\ldots,L.
    \label{eq:selected_distribution}
\end{equation}
The resulting subset distribution is
$\mathbf{p}(\boldsymbol{\delta})
=
(p_1(\boldsymbol{\delta}),\ldots,
p_L(\boldsymbol{\delta}))$.
% Since each trajectory histogram is normalized, every
% selected trajectory contributes total probability mass
% $1/K$, regardless of its number of windows.

We measure the discrepancy between the reference
distribution $\boldsymbol{\rho}_V$ and the selected
subset distribution $\mathbf{p}(\boldsymbol{\delta})$
using optimal transport.
Let
$\boldsymbol{\Pi}\in\mathbb{R}_{\geq 0}^{L\times L}$
denote a transport plan, where $\Pi_{\ell j}$ represents
the probability mass transported from prototype $c_\ell$
in the reference distribution to prototype $c_j$ in the
selected distribution.
Both $\ell$ and $j$ index the same set of $L$ shared
behavior prototypes.
Using the ground cost
$C_{\ell j}=\|c_\ell-c_j\|_2^2$, we formulate the joint selection and transport
problem as
% \begin{equation}
% \label{eq:vgot_objective}
% \begin{aligned}
% \min_{\boldsymbol{\delta},\,\boldsymbol{\Pi}}\quad
% &
% \sum_{\ell=1}^{L}\sum_{j=1}^{L}
% C_{\ell j}\Pi_{\ell j}
% \\
% \text{s.t.}\quad
% &
% \sum_{j=1}^{L}\Pi_{\ell j}
% =
% \rho_{V,\ell},
% \quad \forall \ell,
% \\
% &
% \sum_{\ell=1}^{L}\Pi_{\ell j}
% =
% p_j(\boldsymbol{\delta}),
% \quad \forall j,
% \\
% &
% \sum_{i=1}^{N}\delta_i=K,
% \\
% &
% \sum_{i=1}^{N}\delta_i\hat{V}_i
% \geq K\nu,
% \\
% &
% \delta_i\in\{0,1\},
% \quad \forall i,
% \\
% &
% \Pi_{\ell j}\geq 0,
% \quad \forall \ell,j.
% \end{aligned}
% \end{equation}

% \wj{check whether we can use the following description}
\begin{equation}
\begin{aligned}
\min_{\boldsymbol{\delta},\,\boldsymbol{\Pi}}\quad
& \sum\nolimits_{\ell,j} C_{\ell j}\Pi_{\ell j} \\
\text{s.t.}\quad
& \sum\nolimits_j \Pi_{\ell j} = \rho_{V,\ell},
  && \forall\,\ell, \\
& \sum\nolimits_\ell \Pi_{\ell j} = p_j(\boldsymbol{\delta}),
  && \forall\,j, \\
& \sum\nolimits_i \delta_i = K,
  && \sum\nolimits_i \delta_i \hat V_i \ge K\nu, \\
& \boldsymbol{\delta} \in \{0,1\}^{N},
  && \boldsymbol{\Pi} \in \mathbb{R}_{\ge 0}^{L\times L}.
\end{aligned}
\end{equation}

Here, $i\in\{1,\ldots,N\}$,
$\ell,j\in\{1,\ldots,L\}$, and $\nu$ specifies the
minimum mean predicted replay validity of the selected
subset.
The first two constraints ensure that the transport
plan has marginals $\boldsymbol{\rho}_V$ and
$\mathbf{p}(\boldsymbol{\delta})$.
The remaining constraints enforce the selection budget,
the mean validity requirement, and the domains of the
optimization variables.

Predicted validity influences selection in two
complementary ways.
Reference weighting determines which source behaviors
receive greater emphasis, while the global validity
constraint controls the mean predicted reliability of
the trajectories selected to represent those behaviors.

\subsubsection{Subset Optimization}
We first relax the binary selection variables to
$0\leq\delta_i\leq 1$ and jointly optimize
$\boldsymbol{\delta}$ and $\boldsymbol{\Pi}$ over
the full candidate pool.
Since the reference distribution, trajectory histograms,
predicted validities, and transport costs are fixed,
and $\mathbf{p}(\boldsymbol{\delta})$ is linear in
$\boldsymbol{\delta}$, the relaxed problem is a
linear program.

We construct a discrete subset through rounding
followed by bounded trajectory swaps, obtaining
$K$ demonstrations that satisfy the global validity
constraint.
The predicted validities, behavior prototypes, and
trajectory histograms remain fixed throughout
optimization.

%% file: 04Experiment.tex
\begin{table}[!htbp]
\centering
\footnotesize
\setlength{\tabcolsep}{2pt}
\caption{Simulation dataset and real-replay statistics.}\label{tab:dataset_statistics}
\begin{tabular}{lccccc}
\toprule
Task &
\shortstack{Sim.A\\ Traj.} & 
\shortstack{Sim.B\\Adaptation\\ Replays} & 
\shortstack{Sim.B\\Adaptation\\ Replays SR} &
\shortstack{Real\\Adaptation\\ Replays} &
\shortstack{Real\\Adaptation\\ Replay SR} \\
\midrule
Cube Stack  & 1,200 & 32 & $81.3\%$ & 64 & $70.3\%$ \\
Open Drawer & 1,200 & 32 & $37.5\%$ & 51 & $62.7\%$ \\
Pen in Cup  & 600   & 32 & $28.1\%$ & 27 & $44.4\%$ \\
Cup Stack   & 600   & 32 & $65.6\%$ & 23 & $56.5\%$ \\
\bottomrule
\end{tabular}

\vspace{-4mm}
\end{table}
\section{Experiments}
Our experiments address the following research questions:
\textbf{RQ1:} Does CAST accurately predict replay validity with few target replays?
\textbf{RQ2:} Does CAST improve policy success in sim-to-sim and sim-to-real transfer?
\textbf{RQ3:} How does each component contribute to CAST?
\textbf{RQ4:} How do the validity threshold and data budget affect CAST?

\begin{figure*}[t]
  \centering
  \vspace*{5pt}

  \begin{minipage}[t]{0.62\textwidth}
    \centering
    \includegraphics[width=\linewidth]{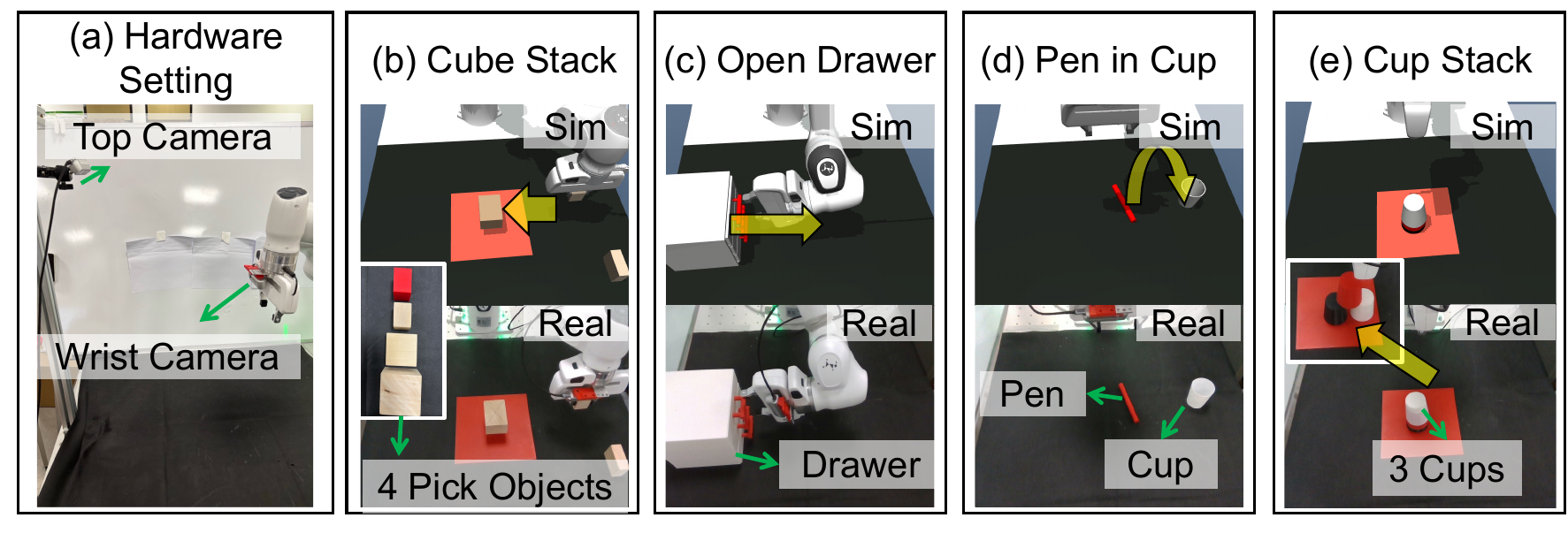}
    \caption{Experimental setup and manipulation tasks. (a) Hardware configuration with a Franka Research 3 robot and two RGB cameras mounted above the workspace and on the robot wrist. (b--e) The four evaluation tasks.}
    \label{fig:3experimentset}
  \end{minipage}
  \hfill
  \begin{minipage}[t]{0.37\textwidth}
    \centering
    \includegraphics[width=\linewidth]{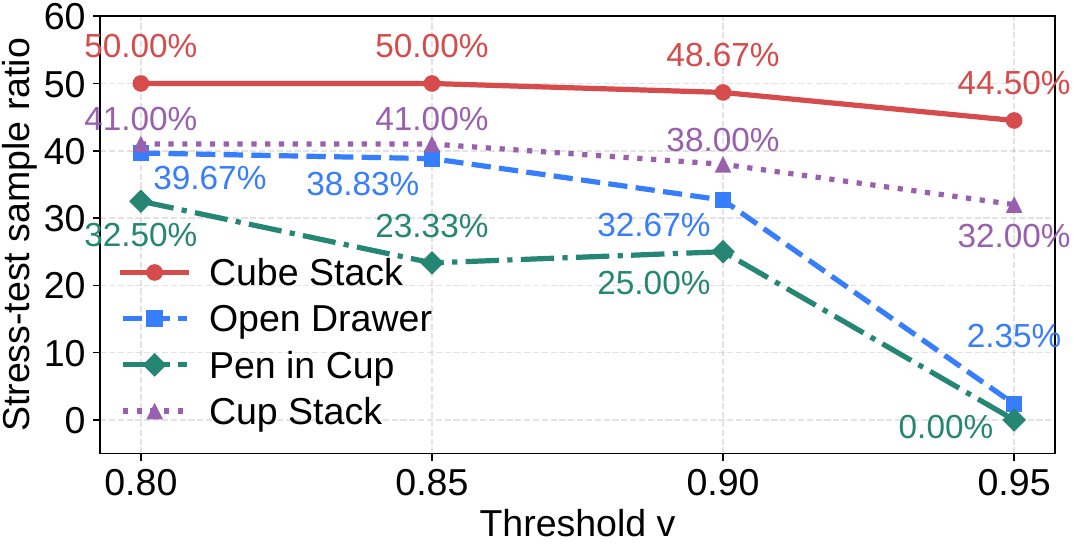}
    \caption{Effect of the validity threshold $\nu$ on the proportion of stress-test trajectories in the selected subset. The subset size may vary across thresholds.}
    \label{fig:experimentrq31}
  \end{minipage}

  % \vspace{-2mm}
\end{figure*}
% \begin{figure*}[t]
%   \centering
%   \includegraphics[scale=0.4]{Figures/3exp.pdf}
%   \caption{ Experimental setup and manipulation tasks.}
%   \vspace{-2mm}
%   \label{fig:3experimentset}
% \end{figure*}

\subsection{Experimental Setup}
% \al{We can remove the following paragraph if space is tight.} We evaluate CAST on four manipulation tasks: Cube Stack, Open Drawer, Pen in Cup, and two-step Cup Stack. These tasks cover different interaction patterns, including support stability, articulated object manipulation, precision insertion, and multi-stage placement. For all tasks, the downstream policy is trained exclusively on simulated trajectories and deployed on the real robot. A small number of real robot replays are used only to calibrate trajectory validity. Further details are provided in Appendix.

\subsubsection{Hardware and Simulation}
 We use a Franka Research 3 with a parallel gripper and two Intel RealSense RGB cameras (top and wrist views), with corresponding simulations in MuJoCo~\cite{mujoco}. Models are trained on four NVIDIA L20 GPUs and deployed on one. We construct source Simulation A and target Simulation B, with B calibrated for physical parameters and robot execution errors. For meta-training, we construct four auxiliary training domains and one held-out development domain by varying the object masses, controller's translational stiffness and sliding friction in Simulation B.
% Workspace and object dimensions in the simulation environment are measured from the real setup, while camera calibration is used to reproduce comparable scene geometry and viewpoints in simulation. 

\subsubsection{Datasets}
We evaluate CAST on four manipulation tasks, illustrated in
Figure~\ref{fig:3experimentset}.
\textbf{Cube Stack: }
% The robot picks up one cube and places it on an existing stack. A trial is successful if the resulting stack remains stable after release. The scene contains four cubes and includes variants with two, three, and four layers, using different cubes at each stack height.
Place a cube on an existing stack and maintain stability after release, with two-, three-, and four-layer configurations using different cubes.
\textbf{Open Drawer: }
% The robot grasps the handle of the top compartment of a three-layer drawer and pulls it open. Success requires the drawer to remain open beyond a predefined distance without leaving its guide rails.
Open the top compartment of a three-layer drawer beyond a predefined distance without leaving its guide rails.
\textbf{Pen in Cup: }
% The pen is modeled as an elongated cylinder. The robot must pick it up, place it inside a cup, and leave it in a stable final configuration.
Place an elongated cylindrical pen inside a cup in a stable configuration.
\textbf{Cup Stack: }
% Three cups are initially stacked together and must be rearranged into a triangular configuration. This is a two-step task requiring two consecutive pick-and-place operations.
Rearrange three initially stacked cups into a triangular configuration through two consecutive pick-and-place operations.

We generate trajectories for all four tasks in Simulation A and retain only successful ones. For each task, the source dataset consists of an equal mixture of nominal trajectories and stress-test trajectories. The latter intentionally incorporate task-specific behaviors that may be sensitive to changes in dynamics and control, while still satisfying the source-domain success criterion. For both sim-to-sim and sim-to-real experiments, we replay a small subset of source trajectories for evaluator adaptation in the corresponding target domain (Simulation B or the real world) to calibrate trajectory validity. Target-domain replay outcomes are used exclusively for validity calibration, while downstream policies are trained solely on curated source-domain data. Table~\ref{tab:dataset_statistics} summarizes the dataset and replay statistics.

% \begin{table}[t]
% \centering
% \small
% \caption{Simulation dataset and real-replay statistics.}
% \label{tab:dataset_statistics}
% \begin{tabular}{lccc}
% \toprule
% \textbf{Task} &
% \textbf{Sim. Traj.} &
% \textbf{Real Replays} &
% \textbf{Real Success} \\
% \midrule
% Cube Stack  & 1,200 & 64 & $70.31\%$ \\
% Open Drawer & 1,200 & 60 & $68.33\%$ \\
% Pen in Cup  & 600   & 24 & $41.67\%$ \\
% Cup Stack   & 600   & 24 & $58.33\%$ \\
% \bottomrule
% \end{tabular}
% \end{table}
\begin{table}[!htbp]
\centering
\caption{Replay validity prediction performance (AUROC $\uparrow$)
in sim-to-sim and sim-to-real settings across four tasks.}
\label{tab:validity_prediction}
\footnotesize
\setlength{\tabcolsep}{2pt}
\begin{tabular}{lcccc}
\toprule
Method
& \shortstack{Cube Stack}
& \shortstack{Open Drawer}
& \shortstack{Pen in Cup}
& \shortstack{Cup Stack} \\
\midrule
\multicolumn{5}{l}{\textit{Sim-to-Sim (32 target replays)}} \\
% Support-rate constant & 0.500 & 0.500 & 0.500 & 0.500 \\
MTL + Adapt.          & 0.721 & 0.693 & 0.587 & 0.548 \\
Meta w/o Adapt.       & 0.216 & 0.153 & 0.646 & 0.516 \\
\textbf{CAST}~(Ours)         & \textbf{0.782} & \textbf{0.853}
                      & \textbf{0.691} & \textbf{0.697} \\
\midrule
\multicolumn{5}{l}{\textit{Sim-to-Real (10 target replays)}} \\
% Support-rate constant & 0.500 & 0.500 & 0.500 & 0.500 \\
MTL + Adapt.          & 0.586 & 0.500 & 0.643 & 0.350 \\
Meta w/o Adapt.       & 0.522 & 0.443 & 0.557 & 0.275 \\
\textbf{CAST}~(Ours)        & \textbf{0.702} & \textbf{0.670}
                      & \textbf{0.671} & \textbf{0.625} \\
\bottomrule
\end{tabular}
\end{table}
\subsubsection{Baselines and Metric}

We compare CAST with five data selection baselines: \textbf{Full Data} trains on the complete simulation-successful pool.
\textbf{Random} uniformly samples $K$ trajectories without replacement, matching the size of the subset selected by CAST. \textbf{DemInf} \cite{HejnaJ2025deminf} ranks trajectories using state-action mutual information. \textbf{IWR}~\cite{xie2025data} retrieves trajectories based on their relevance to the same small target dataset used by CAST. \textbf{CUPID}~\cite{agia2025cupid} uses influence
functions and 100 closed-loop policy rollouts in the
target simulator to estimate the contribution of
individual demonstrations to policy performance
and select trajectories accordingly. All selection methods retain 50\% of the source trajectories, and all policies use the same architecture and training budget.
We additionally compare CAST with two internal variants: \textbf{OT}, which selects trajectories using optimal transport to preserve the observation–state–action distribution of the source dataset; \textbf{Only-V}, which selects by predicted validity. 
% These variants isolate the contribution of each dimension and the validity-constrained selection objective.
% Our primary metric is the number of successful real robot trials out of 30 executions for each method and task.
We evaluate trajectory validity prediction using the area under the receiver operating characteristic curve (AUROC), computed from predicted validity scores and binary target-domain replay outcomes.
For downstream policy evaluation, we report the task success rate (SR). Each policy is evaluated over 100 trials in simulation and 30 trials in the real world.

\subsubsection{Implementation Details}
%Models and 

We use Diffusion Policy~\cite{chi2023diffusionpolicy} as the downstream policy. The policy takes RGB images from the top and wrist camera, and robot proprioception states as input and predicts delta end-effector actions with an action horizon of 8. For each auxiliary domain, we collect 96 binary replay labels by executing recorded source action sequences once in the corresponding environment. We construct trajectory distributions over 64 prototypes. For validity-guided optimal transport selection, we solve the constrained optimal transport problem through continuous relaxation, rounding, and local swaps. For each task, we set the selection budget to $K=0.5N$, where $N$ is the total number of source trajectories. Since predicted validity scores vary in scale across tasks, we set the task-specific validity threshold $\nu$ to the original-scale score corresponding to a normalized validity score of 0.85. 
% All methods use the same downstream policy architecture and matched training budgets.

%\subsection{RQ1: Does calibrated validity predict real-replay success?}
% \begin{figure}[t]
%   \centering
%   \includegraphics[scale=0.35]{Figures/oof_validity_tier_vs_real_success_line_replot.pdf}
%   \caption{Observed real-world success across predicted validity levels. Error bars denote 95\% Wilson confidence intervals.}
%   \vspace{-2mm}
%   \label{fig:experimentrq31}
% \end{figure}

\begin{table*}[!htbp]
\centering
\vspace*{5pt}
\caption{Task success rates in sim-to-sim and sim-to-real transfer across four manipulation tasks.}
\label{tab:main_results}
\footnotesize
\setlength{\tabcolsep}{4pt}
\begin{tabular}{lcccc|cccc}
\toprule
\multirow{2}{*}{Method}
& \multicolumn{4}{c|}{Sim-to-Sim}
& \multicolumn{4}{c}{Sim-to-Real} \\
\cmidrule(lr){2-5}
\cmidrule(lr){6-9}
& Cube Stack & Open Drawer & Pen in Cup & Cup Stack
& Cube Stack & Open Drawer & Pen in Cup & Cup Stack \\
\midrule
Full
& 48.0\% & 24.0\% & 38.0\% & 22.0\%
& 23.3\% & 36.7\% & 16.7\% & 33.3\% \\
Random
& 54.0\% & 18.0\% & 38.0\% & 30.0\%
& 26.7\% & 46.7\% & 13.3\% & 40.0\% \\
IWR
& 47.0\% & 28.0\% & 24.0\% & 36.0\%
& 43.3\% & 33.3\% & 30.0\% & 43.3\% \\
DemInf
& 38.0\% & 22.0\% & 22.0\% & 17.0\%
& 10.0\% & 56.7\% & 40.0\% & 36.7\% \\
CUPID
& 47.0\% & 27.0\% & 42.0\% & 32.0\%
& 50.0\% & 56.7\% & 16.7\% & 46.7\% \\
\textbf{CAST (Ours)}
& \textbf{62.0\%} & \textbf{32.0\%}
& \textbf{45.0\%} & \textbf{43.0\%}
& \textbf{70.0\%} & \textbf{66.7\%}
& \textbf{53.3\%} & \textbf{56.7\%} \\
\midrule
\multicolumn{9}{l}{\textit{Ablation Study}} \\
OT
& 55.0\% & 30.0\% & 39.0\% & 26.0\%
& 53.3\% & 46.7\% & 30.0\% & 43.3\% \\
Only-V
& 53.0\% & 22.0\% & 43.0\% & 22.0\%
& 43.3\% & 33.3\% & 46.7\% & 30.0\% \\
\bottomrule
\end{tabular}
\end{table*}
\noindent
\subsubsection{Validity Score Evaluation (RQ1)}
We evaluate replay validity prediction on four tasks in both sim-to-sim and sim-to-real settings. We compare CAST with two baselines: multi-task learning with target adaptation (MTL + Adapt.) and meta-learning without target adaptation (Meta w/o Adapt.). MTL replaces meta-training with supervised learning while using the same auxiliary and target data budgets, encoder architecture, and adaptation procedure as CAST. For replay validity evaluation, we adapt the evaluator using 32 target replay labels in sim-to-sim experiments and compute AUROC on all remaining simulated trajectories. In sim-to-real experiments, where replay labels are more costly to obtain, we use 10 labels for adaptation and evaluate AUROC on the remaining collected replays. For downstream data curation, CAST uses 32 target replay labels in sim-to-sim experiments and all collected real robot replay labels in sim-to-real experiments to adapt the evaluator before selecting demonstrations. We report AUROC ($\uparrow$) to measure discrimination between successful and failed replays. As shown in Table~\ref{tab:validity_prediction}, CAST consistently outperforms all baselines across the four tasks, achieving an average AUROC of 0.756 in simulation and 0.667 on real robots, compared with 0.637 and 0.520 for MTL, respectively. CAST also consistently outperforms the meta-trained predictor without target adaptation. These results demonstrate the benefits of meta-learning and target adaptation for predicting replay validity with limited target feedback.

\noindent
\subsubsection{Overall Downstream Performance (RQ2)} 
We evaluate whether CAST improves downstream policy performance in both sim-to-sim and sim-to-real settings. Table~\ref{tab:main_results} compares CAST with existing data curation methods. In sim-to-sim transfer, CAST outperforms the strongest baseline by 14.8\%, 14.3\%, 7.1\%, and 19.4\% on Cube Stack, Open Drawer, Pen in Cup, and Cup Stack, respectively. In sim-to-real transfer, CAST achieves relative improvements of 40.0\%, 17.6\%, 33.3\%, and 21.4\% across the four tasks. Training on the complete pool of successful simulation demonstrations is not always optimal, underperforming random selection on two tasks in simulation and three tasks on real robots. Existing curation methods, including IWR, DemInf, and CUPID, exhibit task-dependent performance. These results highlight the limitations of relying solely on simulator-defined success and demonstrate the benefits of jointly considering target replay validity and behavioral coverage for cross-domain trajectory curation. The higher real-world success rates may partly reflect differences in evaluation conditions. Our simulated target combines broader initial object placements with deliberate changes to object mass and friction, which can make transfer more challenging. Meanwhile, close visual alignment between the source simulation and the physical setup can facilitate real-world transfer.
\noindent
\subsubsection{Ablation Study (RQ3)} 
We next examine the contributions of replay validity and behavioral coverage to trajectory curation. As shown in Table~\ref{tab:main_results}, Only-V selects trajectories solely based on predicted replay validity, while OT considers behavioral coverage without incorporating validity. In sim-to-sim transfer, OT and Only-V achieve average success rates of 37.5\% and 35.0\%, respectively, whereas CAST achieves 45.5\%. Across 120 real robot trials, OT and Only-V achieve overall success rates of 43.3\% and 38.3\%, respectively, whereas CAST reaches 61.7\% and consistently outperforms both variants across all four tasks. These results suggest that considering either replay validity or behavioral coverage alone limits the effectiveness of trajectory curation. Jointly considering both factors enables CAST to better balance target execution reliability and behavioral coverage, leading to improved downstream policy performance.
% \begin{table}[t]
% \centering
% \small
% \setlength{\tabcolsep}{3pt}
% \caption{Ablation study of learnability and validity over 30 real-world trials. The best result is shown in bold.}
% \label{tab:ablation_results}
% % \setlength{\tabcolsep}{10pt}
% % \renewcommand{\arraystretch}{1.15}
% \begin{tabular}{lcccc}
% \toprule
% \textbf{Method}
% & \textbf{Cube Stack}
% & \textbf{Open Drawer}
% & \textbf{Pen in Cup}
% & \textbf{Cup Stack} \\
% \midrule
% Only-L
% & $12/30$
% & $14/30$
% & $7/30$
% & $11/30$ \\

% Only-V
% & $15/30$
% & $16/30$
% & $10/30$
% & $9/30$ \\

% $L \times V$
% & $19/30$
% & $19/30$
% & $\mathbf{15/30}$
% & $14/30$ \\

% \textbf{CAST}
% & $\mathbf{25/30}$
% & $\mathbf{21/30}$
% & $14/30$
% & $\mathbf{17/30}$\\
% \bottomrule
% \end{tabular}

% \end{table}

% \vspace{-5mm}
\begin{table}[!htbp]
\centering
\caption{Effect of the data selection budget on policy
success rates in sim-to-sim transfer.}
\label{tab:budget_sensitivity}
\footnotesize
\setlength{\tabcolsep}{4pt}
\begin{tabular}{ccccc}
\toprule
$K/N$
& \shortstack{Cube Stack}
& \shortstack{Open Drawer}
& \shortstack{Pen in Cup}
& \shortstack{Cup Stack} \\
\midrule
25\% & \textbf{62.0\%} & 21.0\% & 26.0\% & 29.0\% \\
50\% & \textbf{62.0\%} & \textbf{32.0\%} & \textbf{45.0\%} & 43.0\% \\
75\% & 46.0\% & 29.0\% & 44.0\% & \textbf{44.0\%} \\
\bottomrule
\end{tabular}
\end{table}
\noindent
%\subsection{RQ4: How do the validity requirement and data budget affect CAST?}
\subsubsection{The Impact of $K$ and $\nu$ (RQ4)} 
We investigate the effects of $K$ and $\nu$ in the sim-to-sim setting. As shown in Table~\ref{tab:budget_sensitivity}, retaining too few trajectories may limit behavioral coverage, whereas retaining too many may reintroduce less reliable demonstrations. For cross-task comparison, the validity thresholds shown in the figure are expressed on the normalized scale.
Figure~\ref{fig:experimentrq31} shows that increasing $\nu$ generally reduces the proportion of stress-test trajectories, which are generated under tighter placement, contact, or motion margins. This suggests that stricter validity requirements favor trajectories with greater execution margins. Notably, nominal and stress-test labels are used only for post hoc analysis and are not available to CAST during selection.

%% file: 07Conclusion.tex
\section{Conclusion}
This work studied how target execution conditions should inform the curation of successful simulation demonstrations. We introduced replay validity as a criterion for assessing whether recorded source actions remain effective beyond the source environment. CAST makes this criterion available for untested trajectories through auxiliary-domain meta-learning and adaptation from sparse target replay feedback, then incorporates it into optimal transport selection. Our results support a view of data curation that jointly considers which demonstrations are likely to remain valid and how their behaviors complement one another as training data. Limited target execution feedback can therefore guide the behavioral composition of simulation datasets, improving downstream policy learning while retaining source demonstrations as the sole training data.
% \al{Conclusion could be shorter}
% This work investigates how to curate simulation-successful trajectories for real robot deployment. 
% We distinguished trajectory learnability, which estimates a trajectory's value to the learner, from deployment validity, which estimates whether its simulator-defined success remains reliable under real execution. 
% Based on this insight, we introduce CAST, 
% a real-calibrated curation framework that calibrates trajectory validity from sparse real replays and selects a fixed-budget dataset by maximizing learnability subject to a dataset-level validity requirement.
% Across four manipulation tasks, CAST achieves the highest observed real robot success rate and improves over the strongest task-specific baselines by an average of 40.8\%. 
% %The results show that simulation success and learning value alone are insufficient criteria for constructing training data intended for real deployment. Real-calibrated validity provides the missing information needed to distinguish simulated trajectories that are both valuable to learn and credible to execute.
% These results demonstrate that simulation success and learner-centric utility alone are insufficient for constructing datasets for real deployment, and that real-calibrated validity provides the missing signal for identifying trajectories that are both valuable to learn from and reliable to execute.